%% file: arxiv.tex
\documentclass[10pt,twocolumn,letterpaper]{article}

\usepackage[pagenumbers]{cvpr}  % no line numbers or submission header; page numbers on

\input{preamble}

\definecolor{cvprblue}{rgb}{0.21,0.49,0.74}
\definecolor{figorange}{HTML}{EB6834}
\definecolor{figblue}{HTML}{2A78D6}
\newcommand{\hd}[1]{\begin{tabular}[b]{@{}c@{}}#1\end{tabular}}
\newcommand{\gain}[1]{\rlap{\textsubscript{\textcolor{black!50}{#1}}}}
\usepackage[pagebackref,breaklinks,colorlinks,allcolors=cvprblue]{hyperref}
\usepackage{xcolor}

\title{Screen Time Is Not World Time:\\Two Clocks for Understanding Temporally Desynchronized Video}

\author{Annan Wang$^{1\,\dagger}$\qquad Haoying Li\qquad Xin Li$^{1}$\qquad Kun Xu\\
Tianyi Wei$^{1}$\qquad Kanchan Sarkar$^{\diamond\dagger}$\qquad Weisi Lin$^{1\,\dagger}$
}

\begin{document}

\twocolumn[{%
\renewcommand\twocolumn[1][]{#1}%
\maketitle
\begin{center}
  \centering
  \includegraphics[width=\textwidth]{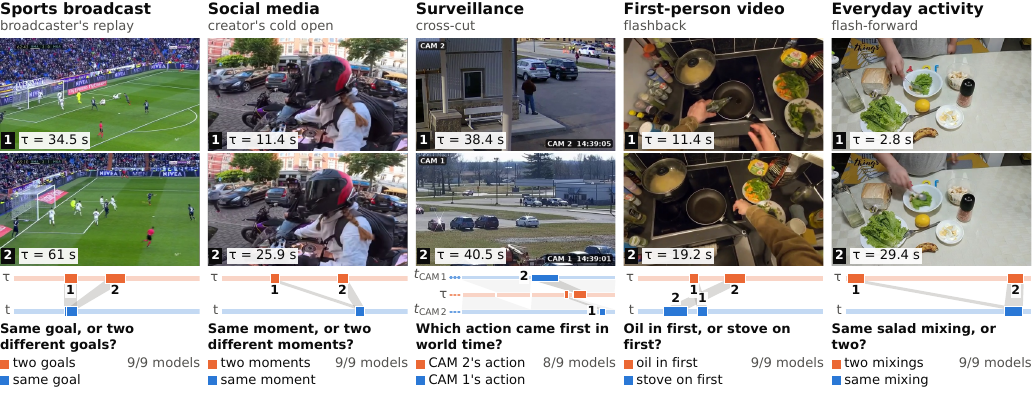}
  \captionof{figure}{%
    \textbf{Common mistakes in large vision-language models: treating screen time as world time.}
    Each column shows two moments from one temporally desynchronized video, and the ribbon maps each clip from screen time $\tau$ (\textcolor{figorange}{orange}) to world time $t$ (\textcolor{figblue}{blue}).
    The \textcolor{figorange}{orange} answer follows the screen clock and the \textcolor{figblue}{blue} one the world clock; at least eight of the nine models we test choose \textcolor{figorange}{orange}, mistaking screen time for world time.
    Our training method, DTR, places each event on both clocks and recovers the correct (\textcolor{figblue}{blue}) answer.
  }
  \label{fig:teaser}
\end{center}
\vspace{0.6em}
}]

{\let\thefootnote\relax\footnotetext{$^{1}$Nanyang Technological University, Singapore. $^{\diamond}$Project Lead. $^{\dagger}$Corresponding Author: Annan Wang $<$annan001@e.ntu.edu.sg$>$, Kanchan Sarkar, Weisi Lin $<$wslin@ntu.edu.sg$>$.}}

\input{arxiv/sec/0_abstract}
\input{arxiv/sec/1_intro}
\input{arxiv/sec/2_related}
\input{arxiv/sec/3_clocks}
\input{arxiv/sec/4_data}
\input{arxiv/sec/5_dtr}
\input{arxiv/sec/6_experiments}
\input{arxiv/sec/8_conclusion}

\section*{LLM Usage Statement}
We used LLM-based tools including Codex, Claude, and Gemini to edit wording, grammar, and LaTeX layout, and to assist with code implementation.
The models evaluated in this paper are objects of study.
All methods, experiments, and results were produced and verified by the authors, who take full responsibility for the content of this paper.

{
    \small
    \bibliographystyle{ieeenat_fullname}
    \bibliography{main}
}

\end{document}

%% file: preamble.tex
\usepackage[OT1]{fontenc}

\renewcommand{\paragraph}[1]{\vspace{.5em}\noindent\textbf{#1.}}

\usepackage{colortbl}
\definecolor{grouprow}{gray}{0.92}

%% file: arxiv/sec/0_abstract.tex
\begin{abstract}
We expose a blind spot of open-source vision-language models in video understanding: mistaking screen time for world time.
A video carries two clocks: screen time, the position of a frame on the playback bar, and world time, the actual order and pace in which the depicted events unfold.
Editing techniques such as replays, slow motion and cold opens routinely pull them apart, yet open-source models answer as if the two clocks always agreed.
We formalize this problem as temporally desynchronized video understanding with a screen-to-world clock map, centered on clock-sensitive questions that only the world clock answers correctly.
Counting, ordering or timing events in edited video requires the world clock. Since current benchmarks do not isolate this ability, we build TwoclockBench, with 17,724 questions on 2,867 videos from five common domains.
We find that nine recent open-source models score at most 57.9\% on clock-sensitive questions and mostly give the screen-time answer.
The same questions on synchronized clips show that desynchronization causes the failure.
To address this problem, we propose Dual-Time Representation (DTR), a chain-of-thought training method that makes the model reason about time at inference.
Before answering, the model writes an event table that places every event occurrence on both clocks.
We also build TwoclockMix, a training set that pairs each clip with its clock map to supervise this table.
DTR improves the benchmark accuracy from 50.7-57.2\% to 90.9-92.7\% in three models.
Across three general video QA benchmarks, answer-only training, which fine-tunes on the answer alone, loses 8.2-18.9 points, while DTR gains 0.3-6.6 points.
DTR learns the world clock without eroding general video understanding ability and writes an event table that can be checked against the video.
\end{abstract}

%% file: arxiv/sec/1_intro.tex
\section{Introduction}
\label{sec:intro}

Many videos do not play events in the order they happened: broadcasters replay a goal, creators open with a teaser of a later moment, and incident reviews cut between cameras that recorded simultaneously.
Yet many applications need the real chronology of the depicted events, such as event counting in sports analytics, temporal localization in video summarization and retrieval, and cross-camera event ordering in surveillance forensics.
Current vision-language models struggle to recover this chronology: they order actions far worse than people~\cite{zhang2024vinoground,ballout2025splice} and often miss the order of events~\cite{ahn2026what}.
As \cref{fig:teaser} shows, at least eight of the nine recent open-source models~\cite{bai2025qwen3vl,qwen35,qwen36,glm46v,gemma2026gemma4,wang2025internvl35} answer according to the order in which events appear on screen, whereas viewers still know what happened in the world and when~\cite{smith2012attentional,bordwell1985narration,schwan2010watching}.
This paper shows that \textbf{screen time is not world time} and studies \emph{temporally desynchronized video understanding}: answering temporal questions about events whose playback order or timing differs from their own.

We formalize the task with two clocks (\cref{sec:clocks}).
\emph{Screen time} $\tau$ is where a frame sits on the playback bar, \emph{world time} $t$ is when the depicted event took place in the original footage, and a \emph{clock map} $g$ links the two.
A video is \emph{temporally desynchronized}, or \emph{desynchronized} for short, when $g$ is not the identity, as in the eight common forms of \cref{fig:edits}, from replays and flashbacks to slow motion and cross-cuts.

Existing benchmarks rarely contain videos whose two clocks disagree.
General and temporal benchmarks only ask what happens in a stream~\cite{patraucean2023perception,fu2025videomme,liu2024tempcompass}, and many of their questions remain answerable with shuffled frames~\cite{feng2025breaking,ahn2026what}.
None tests the world clock systematically across forms of desynchronization.
To measure this ability directly, we build TwoclockBench, which tests whether a model answers by the world clock (\cref{sec:data}).
It holds 17,724 questions, 8,254 of them clock-sensitive\footnote{A question is \emph{clock-sensitive} when the screen clock and the world clock give different answers, so only the world clock answers it correctly, and \emph{clock-invariant} when the two clocks give the same answer (\cref{sec:clocks}).}, on 2,867 desynchronized videos from five domains: sports, social media, everyday activity, surveillance and surgery.
The clips cover all eight forms of desynchronization, and we pose questions again on the synchronized source clip to tie each failure to desynchronization.
Nine recent open models reach 48.0-68.0\% overall, against 87.5\% for people.
The shortfall comes from confusing the two clocks: the models answer clock-invariant questions far better than clock-sensitive ones, mostly give the screen-time answer when they err, and lose about half or more of what they solve on synchronized clips.

The most direct way to train for this task is answer-only training, which takes the answer itself as the target.
Yet one option letter can be fit without working out when events happened, and fine-tuning toward one narrow skill can erase earlier competence~\cite{kirkpatrick2017overcoming,zhai2024investigating,zhu2026teach}.
To overcome these challenges, we propose Dual-Time Representation (DTR), which adds a chain of thought to the target so that the model learns to reason about time at inference.
Before answering, the model writes an event table that places every occurrence on both clocks and links repeats of the same event.
To facilitate training, we build TwoclockMix with 69,562 training samples that combine real and synthesized desynchronized clips with synchronized ones, on videos disjoint from every test set.
Experiments show that DTR improves the benchmark accuracy from 50.7-57.2\% to 90.9-92.7\%.
Trained with the same samples and settings, DTR exceeds answer-only training by 3.1-4.4 points on clock-sensitive questions.
On Qwen3-VL-8B, removing the world-time column from the table removes most of this lead (\cref{sec:ablation}).
On three general video QA benchmarks, answer-only training loses 8.2-18.9 points, while DTR gains 0.3-6.6 points.
This shows that DTR acquires the world clock while preserving, and even improving, general video understanding.
It also leaves a table that a reader can check against the footage (\cref{fig:cases,fig:detail}).

To summarize, our contributions are:
\begin{itemize}
  \item A formulation of temporally desynchronized video understanding with two clocks linked by a clock map, which unifies eight common forms of desynchronization into one testable property, the clock-sensitive question.
  \item TwoclockBench and TwoclockMix, to our knowledge the first benchmark and training set for temporally desynchronized video with synchronized counterparts, which fill the gaps in evaluating and in learning to recover world time from video, respectively.
  \item Dual-Time Representation, a chain-of-thought training method whose event table on both clocks makes the model reason about time at inference, exceeding answer-only training on clock-sensitive questions, reducing screen-clock errors and improving general video QA.
\end{itemize}

%% file: arxiv/sec/2_related.tex
\section{Related work}
\label{sec:related}

\paragraph{Temporal video benchmarks}
Broad video benchmarks~\cite{patraucean2023perception,xiao2021nextqa,fu2025videomme,li2024mvbench} have examined temporal understanding from many angles, yet nearly all of them take the playback order as the true order of events.
To evaluate temporal ability, targeted benchmarks probe specific skills.
Test of Time, TempCompass and arrow-of-time studies probe the order, speed and direction of events~\cite{bagad2023test,liu2024tempcompass,xue2025seeing,matta2025which}, and TemporalBench probes fine-grained temporal dynamics~\cite{cai2024temporalbench}.
Vinoground, SPLICE, TempCloze and VECTOR test the order of actions, clips and events~\cite{zhang2024vinoground,ballout2025splice,pei2026tempcloze,ahn2026what}.
ReXTime tests reasoning across distant moments~\cite{chen2024rextime}, TOMATO and Lost in Time test visual temporal reasoning~\cite{shangguan2025tomato,cores2024lost}, V-STaR tests when and where events happen~\cite{cheng2026vstar}, and Video-MME-Logical tests tracking, counting and ordering at controlled difficulty~\cite{kwan2026videommelogical}.
Many questions in these benchmarks can still be answered with the frames shuffled~\cite{feng2025breaking,ahn2026what}, and Time Blindness and TimeBlind make timing the only cue but keep it on the stream's own timeline~\cite{upadhyay2026time,li2026timeblind}.
Our proposed TwoclockBench covers eight common forms of desynchronization in five domains, gives every question a screen-time and a world-time answer, and pairs most questions on synthesized clips with their synchronized counterparts.

\paragraph{Narrative structure and video editing}
Narrative theory separates story from discourse along order, duration and frequency~\cite{genette1980narrative}, and film theory describes how editing exploits that gap~\cite{bordwell1985narration}.
Vision research on video editing asks how a video was cut.
VEU-Bench and VEBench test whether models recognize and reason about cuts, transitions and shot attributes~\cite{li2025veubench,deng2026vebench}, MovieCuts classifies cut types~\cite{pardo2022moviecuts}, and generation work learns to cut from film~\cite{pardo2021learning}.
NEST annotates event relations, including flashbacks, in 1,005 films~\cite{asgarov2026nest}, and MovieQA, MoviePuzzle, NarrativeTrack and MMR-V test story-level comprehension and reasoning~\cite{tapaswi2016movieqa,wang2023moviepuzzle,ha2026narrativetrack,zhu2026mmrv}.
We extend this line to eight forms of desynchronization in five domains, use contrast pairs to tie each failure to desynchronization, and add a fine-tuning remedy.

\paragraph{Methods for video temporal understanding}
Vision-language models for temporal understanding place events on the one clock of the input stream.
The nine open models we evaluate, from the Qwen3-VL~\cite{bai2025qwen3vl}, Qwen3.5~\cite{qwen35}, Qwen3.6~\cite{qwen36}, GLM-4.6V~\cite{glm46v}, Gemma 4~\cite{gemma2026gemma4} and InternVL3.5~\cite{wang2025internvl35} families, encode frames sampled in playback order and are given only screen time. Qwen3-VL, for example, prefixes each group of frames with its timestamp on the playback bar, such as \texttt{<3.0 seconds>}~\cite{bai2025qwen3vl}.
World time is never given and can only be inferred from what the frames show.
Methods that add temporal skills likewise rely on screen time alone.
Arrow-of-time models~\cite{pickup2014seeing,wei2018learning}, order verification~\cite{misra2016shuffle} and speed estimation~\cite{benaim2020speednet,wu2026seeing} recover direction and playback rate from the frames, which inform only local pieces of $g$.
Chain-of-thought~\cite{wei2022chain} and its visual variants~\cite{mitra2024compositional,fei2024video} add reasoning text before the answer, and MECoT trains on event-by-event descriptions of a video and prompts a chain of thought at inference to recover the order of events~\cite{ahn2026what}.
This reasoning still follows the events in playback order.
Dense captioning~\cite{krishna2017dense,yang2023vid2seq} and temporal grounding~\cite{huang2024vtimellm,guo2025trace} attach timestamps to events.
TEMPURA and EventLens train event segmentation and structure recovery~\cite{cheng2026tempura,zhang2026eventlens}, and ViKey overlays frame indices on the input~\cite{lee2026vikey}.
Yet none of them maps screen time to world time.
Our proposed DTR instead writes a chain of thought as a table that gives each occurrence both its screen and world intervals and links a repeat to the event it shows again. Thus, it supervises the whole map, including event identity across distant repeats.

\paragraph{Shortcut learning and forgetting}
Reading the playback bar is a shortcut~\cite{geirhos2020shortcut}.
Clock-sensitive questions expose it the way cue conflict~\cite{geirhos2019imagenet}, contrast sets~\cite{gardner2020evaluating} and changing priors~\cite{agrawal2018dont} expose other shortcuts.
Interpretability work locates this habit inside Qwen2.5-VL~\cite{shi2025causality}.
Fine-tuning away a shortcut can erase earlier competence~\cite{kirkpatrick2017overcoming,zhai2024investigating,zhu2024model}.
Image studies limit this loss by tuning selected layers~\cite{zhu2026teach} or by mixing general data into training~\cite{li2026finetuning}.
We carry the effect to video and show that what the model is trained to output also limits the loss, with all language-model parameters trained and no added general data.

%% file: arxiv/sec/3_clocks.tex
\section{Two clocks}
\label{sec:clocks}

\begin{figure*}[t]
  \centering
  \includegraphics[width=0.95\textwidth]{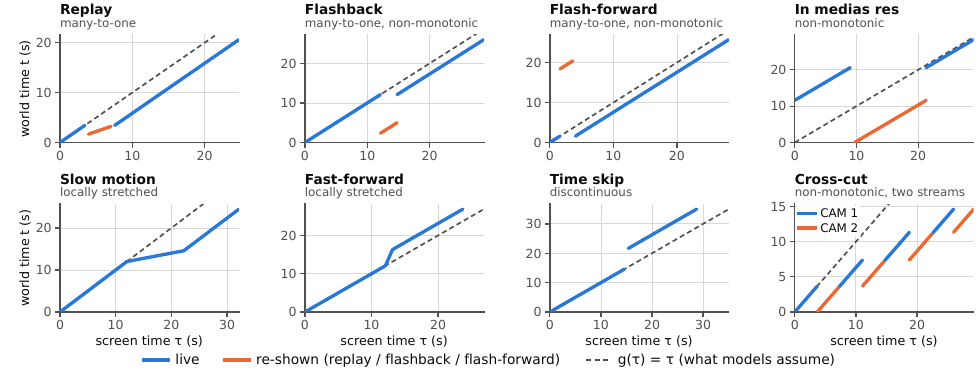}
  \caption{%
    \textbf{Eight forms of desynchronization as clock maps.}
    Each panel plots world time $t$ against screen time $\tau$.
    \textcolor{figblue}{Blue} segments show events live and \textcolor{figorange}{orange} segments re-show them (replay, flashback, flash-forward); the dashed diagonal $g(\tau)=\tau$ is the synchronized case that models assume.
    In the cross-cut panel, \textcolor{figblue}{blue} and \textcolor{figorange}{orange} mark the two cameras.
  }
  \label{fig:edits}
\end{figure*}

Two clocks and a map between them are enough to make temporal desynchronization testable.
The eight common forms of desynchronization become shapes of this one map, and a single property, whether a question's answer changes between the two clocks, tests a model under all of them.
Contrast pairs then tie each failure to the desynchronization.

A video plays over screen time $\tau\in[0,T]$ and shows events that happened at world times $t$; the clock map $g:\tau\mapsto t$ assigns each frame its world time.
World time is the timeline of the depicted events, in seconds along the original, unedited recording, and a question uses only its order and differences.
A synchronized video has $g(\tau)=\tau+c$ for a constant $c$, which is the identity once the two origins are aligned: its slope $\mathrm{d}t/\mathrm{d}\tau$ is 1 throughout and $g$ never jumps.
Each of the eight forms of desynchronization in \cref{fig:edits} breaks this in its own way: the slope changes, $g$ jumps, several screen intervals map to one world interval, world time runs out of order, or two world-time axes share one screen axis.
All eight are standard devices of film and broadcast grammar~\cite{bordwell1985narration}: replay, flashback, flash-forward, in medias res, slow motion, fast-forward, time skip and cross-cut, and \cref{sec:data} describes how we synthesize each.

Let a video contain on-screen occurrences $\{(I_i,a_i)\}_i$, with screen interval $I_i$ and action $a_i$.
A temporal question $q$ defines a function $f_q$ on timed occurrences, such as counting distinct occurrences of an action, comparing two start times or subtracting a start from an end.
Our questions fall into seven families that people routinely ask of video.
\emph{Count} asks how many times an event happened, \emph{same occurrence} whether two clips show one event or two, \emph{order} which of two events came first, \emph{earliest} which came first of all, \emph{immediately before} what came just before an event, \emph{duration} how long an event took, and \emph{gap} how long passed between two events.
On each clock $f_q$ gives one answer,
{\small
\begin{equation}
  y_\tau = f_q\big(\{(I_i,a_i)\}_i\big), \qquad
  y_t = f_q\big(\{(g(I_i),a_i)\}_i\big),
  \label{eq:answers}
\end{equation}
}
of which $y_t$ is correct.
A question is \emph{clock-sensitive} when $y_\tau\neq y_t$ and \emph{clock-invariant} when $y_\tau=y_t$.
Under a replay, for example, two screen intervals map to one world interval, so counting returns 2 on the screen clock and 1 on the world clock.
In the same way, each form of desynchronization makes particular families clock-sensitive.
Replay exposes count and same-occurrence questions, and flashback adds order.
Flash-forward exposes order, same-occurrence and earliest questions, in medias res exposes order, earliest and immediately-before questions, and cross-cut exposes order and immediately-before questions.
Slow motion, fast-forward and time skip expose duration and gap questions.
Clock-sensitive questions test the ability itself, since only the world clock answers them, while clock-invariant questions, which either clock answers, test whether a model perceives the events and understands the question.

To tie each failure to desynchronization itself, for most questions on synthesized clips we also pose the question on the synchronized source clip, with its intervals mapped to that clip, and call the two a \emph{contrast pair}.
The two clocks agree there, so the question becomes clock-invariant and its correct answer is unchanged.
As in contrast sets~\cite{gardner2020evaluating}, each pair keeps the depicted events and the answer fixed and removes only the desynchronization.
A model that answers the synchronized version and misses the desynchronized one has therefore failed on the desynchronization.

%% file: arxiv/sec/4_data.tex
\section{TwoclockBench and TwoclockMix}
\label{sec:data}

\begin{table}[t]
  \caption{%
    \textbf{TwoclockBench.}
    Every question has a screen-time answer, read from playback order, and a correct world-time answer; \emph{clock-sensitive} questions have two different answers and \emph{clock-invariant} ones two equal answers.
    \emph{Contrast pairs} counts questions also posed on the synchronized source clip, where the clocks agree and the correct answer is unchanged.
    $^\dagger$Real desynchronization by broadcaster or creator; other sets are synthesized in all eight forms.
  }
  \label{tab:bench}
  \centering
  \footnotesize
  \setlength{\tabcolsep}{3.2pt}
  \begin{tabular}{@{}lrrrr@{}}
    \toprule
    Domain and source & Videos & Questions & \hd{Clock-\\sensitive} & \hd{Contrast\\pairs} \\
    \midrule
    \rowcolor{grouprow}\multicolumn{5}{@{}l}{\emph{Everyday activity}} \\
    \hspace{4pt}Perception Test~\cite{patraucean2023perception} & 1,200 & 8,797 & 3,886 & 6,938 \\
    \hspace{4pt}Breakfast~\cite{kuehne2014language} & 113 & 1,420 & 440 & 1,266 \\
    \hspace{4pt}EPIC-KITCHENS-100~\cite{damen2022rescaling} & 120 & 1,766 & 539 & 1,580 \\
    \rowcolor{grouprow}\multicolumn{5}{@{}l}{\emph{Sports}} \\
    \hspace{4pt}SoccerNet$^\dagger$~\cite{giancola2018soccernet,deliege2021soccernetv2} & 1,039 & 3,012 & 2,333 & - \\
    \hspace{4pt}OpenTTGames~\cite{voeikov2020ttnet} & 56 & 459 & 156 & 313 \\
    \rowcolor{grouprow}\multicolumn{5}{@{}l}{\emph{Social media}} \\
    \hspace{4pt}SponsorBlock$^\dagger$~\cite{sponsorblock} & 190 & 588 & 389 & - \\
    \rowcolor{grouprow}\multicolumn{5}{@{}l}{\emph{Surveillance}} \\
    \hspace{4pt}MEVA~\cite{corona2021meva} & 120 & 1,381 & 414 & 1,134 \\
    \rowcolor{grouprow}\multicolumn{5}{@{}l}{\emph{Surgery}} \\
    \hspace{4pt}SAR-RARP50~\cite{psychogyios2023sar} & 29 & 301 & 97 & 239 \\
    \midrule
    \textbf{Total} & \textbf{2,867} & \textbf{17,724} & \textbf{8,254} & \textbf{11,470} \\
    \bottomrule
  \end{tabular}
\end{table}

\begin{table*}[t]
  \caption{%
    \textbf{Zero-shot results} (\%).
    \emph{All}: accuracy on all questions; \emph{Clock-sensitive}: accuracy where only the world clock gives the answer, the ability under test; \emph{Clock-invariant}: accuracy where either clock does, a check on perception; \emph{Screen-clock errors}: share of wrong clock-sensitive answers that follow the screen clock.
    On contrast pairs, \emph{Synchronized} is accuracy on the synchronized source clip, \emph{Pair consistency} the share correct on both clips, and \emph{Robustness} the share solved when synchronized that stay solved once desynchronized.
  }
  \label{tab:edited}
  \centering
  \footnotesize
  \setlength{\tabcolsep}{5pt}
  \begin{tabular}{@{}lccccccc@{}}
    \toprule
    & \multicolumn{4}{c}{Desynchronized clips} & \multicolumn{3}{c}{Contrast pairs} \\
    \cmidrule(lr){2-5}\cmidrule(l){6-8}
    Model & All & Clock-sensitive & Clock-invariant & Screen-clock errors & Synchronized & Pair consistency & Robustness \\
    \midrule
    Qwen3-VL-8B-Instruct & 51.3 & 21.5 & 77.2 & 88.1 & 76.9 & 30.2 & 39.3 \\
    Qwen3-VL-8B-Thinking & 58.2 & 31.1 & 81.9 & 92.2 & 90.7 & 33.7 & 37.2 \\
    Qwen3-VL-32B-Instruct & 59.2 & 37.1 & 78.4 & 79.4 & 80.3 & 40.4 & 50.3 \\
    Qwen3.5-9B & 57.2 & 36.9 & 74.8 & 83.2 & 77.6 & 37.8 & 48.7 \\
    Qwen3.6-27B & 68.0 & 57.9 & 76.8 & 72.4 & 86.3 & 46.5 & 53.9 \\
    GLM-4.6V-Flash & 52.1 & 26.1 & 74.7 & 81.2 & 83.1 & 25.5 & 30.7 \\
    Gemma-4-31B-it & 62.8 & 49.9 & 74.0 & 82.0 & 86.9 & 41.4 & 47.6 \\
    Gemma-4-12B-it & 48.0 & 18.9 & 73.4 & 85.3 & 72.6 & 15.8 & 21.8 \\
    InternVL3.5-8B & 50.7 & 27.6 & 70.8 & 85.4 & 58.1 & 29.0 & 49.9 \\
    \bottomrule
  \end{tabular}
\end{table*}

TwoclockBench measures whether a model reads the world clock: it poses temporal questions on temporally desynchronized video from five domains and, where possible, on the synchronized source as well.
Nine recent open models see the events but answer by playback order.
TwoclockMix, a training set on separate videos, supplies what they lack.

TwoclockBench covers five domains where desynchronized video is routine and the question at stake is a temporal one (\cref{tab:bench}).
In everyday activity, tutorials and vlogs speed up, skip and rearrange the steps of ordinary tasks.
Perception Test~\cite{patraucean2023perception} supplies our largest set, Breakfast~\cite{kuehne2014language} adds cooking, and EPIC-KITCHENS-100~\cite{damen2022rescaling} adds head-mounted kitchen video.
In sports, broadcasters replay key moments, often slowed.
SoccerNet-v2 treats linking a replay to its live action as a task of its own~\cite{deliege2021soccernetv2}, and referee support~\cite{held2023vars} depends on telling a replay from a new event.
We take 1,039 clips with the broadcaster's own replays from 88 SoccerNet matches and add table tennis from OpenTTGames~\cite{voeikov2020ttnet}.
On social media, creators open with a preview of a later moment to hold the viewer, which SponsorBlock's crowd labels mark~\cite{sponsorblock}, and we include 190 such videos.
In surveillance, incident review stitches several cameras into one account of what happened first, and we desynchronize the multi-camera footage of MEVA~\cite{corona2021meva}, including cross-cuts between cameras.
In surgery, data science studies the order, count and duration of steps~\cite{maierhein2017surgical} and the team goes back during a procedure to recheck earlier details, so SAR-RARP50~\cite{psychogyios2023sar} adds robot-assisted surgery.

Real clips are desynchronized only by their original broadcasters and creators, and we keep them as published.
To obtain more data and more varied data, we desynchronize chronological footage in the eight forms common in produced video (\cref{fig:edits}) and choose where to apply each from the content of the video.
Synthesized clips thus follow the same forms as real ones, and they also give exact $g$ and synchronized counterparts.
We synthesize each form as follows.
\emph{Replay} repeats an event once or twice right after it plays, optionally slowed or zoomed.
\emph{Flashback} shows an earlier event again later on.
\emph{Flash-forward} opens with a later event and then plays in order, and \emph{in medias res} opens on a middle block $[p,q]$, returns to $[0,p]$ and resumes from $q$.
\emph{Slow motion} plays a segment at $0.25\times$ or $0.5\times$, and \emph{fast-forward} at $2\times$ or $4\times$.
\emph{Time skip} removes 4-10\,s.
\emph{Cross-cut} alternates or inserts two simultaneous clips.
Contrast pairs cover 4,372 of the 5,532 clock-sensitive questions on synthesized clips.

Real clips supply 3,600 of the 17,724 questions and 2,722 of the 8,254 clock-sensitive questions (33.0\%), and we align their two clocks from dataset annotations and frame matching with manual review.
For the soccer broadcasts, we take broadcast time as world time for live footage and link each replay to the action it shows through the SoccerNet replay annotations~\cite{deliege2021soccernetv2}, reviewed by our annotators.
For the previews from SponsorBlock~\cite{sponsorblock}, we match preview frames to the body of the video at 4 frames per second, and our annotators reviewed and corrected the matches.

We evaluate nine recent open models zero-shot, as released: Qwen3-VL at 8B (Instruct and Thinking) and 32B~\cite{bai2025qwen3vl}, Qwen3.5-9B~\cite{qwen35}, Qwen3.6-27B~\cite{qwen36}, GLM-4.6V-Flash~\cite{glm46v}, Gemma 4 at 12B and 31B~\cite{gemma2026gemma4}, and InternVL3.5-8B~\cite{wang2025internvl35}.
We focus on open models for experimental convenience, since they can be deployed locally for both testing and fine-tuning (\cref{sec:exp}).
Each question is posed on its desynchronized clip, and the 11,470 with a synchronized version are posed there as well, for 29,194 responses.
\textbf{\emph{Accuracy}} on all 17,724 questions (\emph{All} in the tables) summarizes the benchmark and is the question-weighted mean of the accuracies by question type.
\textbf{\emph{Clock-sensitive accuracy}} measures the ability under test and \textbf{\emph{clock-invariant accuracy}} perception and question understanding (\cref{sec:clocks}), so high clock-invariant and low clock-sensitive accuracy means failing on the clocks, not on the video.
\textbf{\emph{Screen-clock errors}}, the share of wrong clock-sensitive answers that equal the screen-time answer $y_\tau$, show whether errors come from reading events in playback order; its denominator is each model's own number of wrong clock-sensitive answers.
Three metrics use the contrast pairs on clock-sensitive questions to tie each failure to desynchronization.
\textbf{\emph{Synchronized accuracy}} is accuracy on their synchronized versions, \textbf{\emph{Pair consistency}} is the share answered correctly on both versions, as in contrast consistency~\cite{gardner2020evaluating}, and \textbf{\emph{Robustness}} is their ratio, the share solved when synchronized that remain solved when desynchronized.
Each metric is compared only within its population: clock-sensitive with clock-invariant accuracy, synchronized accuracy with pair consistency.

\begin{table*}[t]
  \caption{%
    \textbf{Real and synthesized clips} (\%).
    TwoclockBench split by who desynchronized the clip: broadcasters and creators (\emph{real}, 3,600 questions, 2,722 clock-sensitive) or we did (\emph{synthesized}, 14,124 questions, 5,532 clock-sensitive); metrics as in \cref{tab:edited}.
  }
  \label{tab:real}
  \centering
  \footnotesize
  \setlength{\tabcolsep}{5pt}
  \begin{tabular}{@{}llcccccccc@{}}
    \toprule
    & & \multicolumn{4}{c}{Real clips} & \multicolumn{4}{c}{Synthesized clips} \\
    \cmidrule(lr){3-6}\cmidrule(l){7-10}
    Model & Method & All & \hd{Clock-\\sensitive} & \hd{Clock-\\invariant} & \hd{Screen-clock\\errors} & All & \hd{Clock-\\sensitive} & \hd{Clock-\\invariant} & \hd{Screen-clock\\errors} \\
    \midrule
    \multicolumn{10}{@{}l}{\emph{Zero-shot}} \\
    Qwen3-VL-8B-Instruct & & 30.4 & 8.4 & 98.5 & 98.4 & 56.6 & 28.0 & 75.0 & 81.6 \\
    Qwen3-VL-8B-Thinking & & 36.8 & 17.5 & 96.6 & 97.2 & 63.7 & 37.8 & 80.4 & 88.9 \\
    Qwen3-VL-32B-Instruct & & 45.3 & 29.2 & 95.2 & 90.8 & 62.7 & 41.0 & 76.7 & 72.7 \\
    Qwen3.5-9B & & 50.7 & 37.8 & 90.7 & 91.3 & 58.8 & 36.5 & 73.2 & 79.3 \\
    Qwen3.6-27B & & 79.4 & 74.0 & 96.2 & 76.8 & 65.1 & 50.0 & 74.8 & 71.3 \\
    GLM-4.6V-Flash & & 34.0 & 15.5 & 91.3 & 78.8 & 56.7 & 31.3 & 73.0 & 82.6 \\
    Gemma-4-31B-it & & 57.5 & 48.1 & 86.4 & 88.2 & 64.1 & 50.8 & 72.7 & 78.8 \\
    Gemma-4-12B-it & & 35.2 & 15.3 & 96.9 & 93.3 & 51.3 & 20.7 & 71.0 & 81.1 \\
    InternVL3.5-8B & & 27.2 & 6.4 & 91.6 & 97.8 & 56.7 & 38.0 & 68.7 & 76.2 \\
    \midrule
    \multicolumn{10}{@{}l}{\emph{Fine-tuned}} \\
    Qwen3-VL-8B & answer-only & 97.5 & 97.4 & 97.7 & 77.1 & 88.1 & 88.1 & 88.0 & 52.4 \\
     & DTR & 98.1 & 98.3 & 97.4 & 77.8 & 91.3 & 93.1 & 90.1 & 48.3 \\
    \addlinespace[2pt]
    Qwen3.5-9B & answer-only & 91.3 & 89.8 & 96.1 & 88.8 & 89.8 & 89.1 & 90.3 & 58.1 \\
     & DTR & 93.4 & 92.8 & 95.0 & 94.4 & 90.2 & 92.2 & 89.0 & 46.0 \\
    \addlinespace[2pt]
    InternVL3.5-8B & answer-only & 97.0 & 97.3 & 96.0 & 77.0 & 86.4 & 86.0 & 86.6 & 52.7 \\
     & DTR & 96.9 & 97.9 & 93.6 & 66.1 & 90.6 & 92.2 & 89.6 & 46.8 \\
    \bottomrule
  \end{tabular}
\end{table*}

The nine models reach 48.0-68.0\% overall (\cref{tab:edited}), below people.
For the human baseline, we sampled 240 benchmark questions at random, one per video, and twelve annotators answered 60 questions each, so each question received three independent responses.
People answer 87.5\% correctly per response and 96.7\% by three-person majority (95\% Wilson interval 93.6-98.3\%), so the questions can be answered from the video.
A model that cannot tell the two clocks apart falls back on the order it sees.
It should then answer clock-invariant questions, miss clock-sensitive ones, give $y_\tau$ when it misses (\cref{eq:answers}) and recover once the clip is synchronized.
The nine models show all four signatures.
Clock-sensitive accuracy is 18.9-57.9\% (mean 34.1\%), and clock-invariant accuracy is 70.8-81.9\% (mean 75.8\%), 18.9-55.7 points higher for every model.
Screen-clock errors make up 72.4-92.2\% of wrong clock-sensitive answers.
Real and synthesized clips show the same failure (\cref{tab:real}).
The two differ in content, since real clips are soccer replays and creators' cold opens and synthesized clips come from six other sources, and their accuracies differ in level, but the pattern is the same in both.
For every model, clock-sensitive accuracy is below clock-invariant accuracy, by 22.2-90.1 points on real clips and 21.9-50.3 on synthesized ones.
The screen-time answer makes up 76.8-98.4\% of wrong clock-sensitive answers on real clips and 71.3-88.9\% on synthesized ones.
On contrast pairs (\cref{sec:clocks}), the models answer 58.1-90.7\% of the synchronized versions correctly, yet their robustness is only 21.8-53.9\%.
Even the most robust model, Qwen3.6-27B at 53.9\%, loses 46.1\% of what it solves on synchronized clips.

\begin{figure*}[t]
  \centering
  \includegraphics[width=\textwidth]{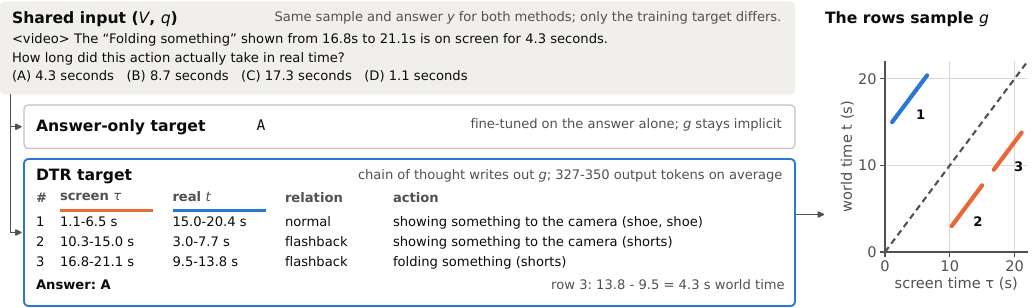}
  \caption{%
    \textbf{Comparison of the answer-only and DTR training methods.}
    Both methods share video, question and answer; the answer-only target is the answer letter alone, the DTR target a chain of thought written as an event table, then the answer; the table's rows sample $g$ (right).
    With a correct table the answer is a lookup: row 3 gives 13.8 - 9.5 = 4.3\,s of world time.
    This duration question is clock-invariant; \cref{fig:cases} shows clock-sensitive ones.
  }
  \label{fig:dtr}
\end{figure*}

Scale and generic reasoning leave the failure in place.
Larger models keep more of what they solve on synchronized clips, with robustness rising from 39.3\% to 50.3\% between Qwen3-VL-8B and 32B and from 21.8\% to 47.6\% between Gemma-4-12B and 31B, yet even the larger ones lose about half of those questions once desynchronized.
Reasoning before the answer raises accuracy but does not make the model more robust to desynchronization.
Qwen3-VL-8B-Thinking exceeds its Instruct sibling by 9.6 points on clock-sensitive questions and by 13.8 points in synchronized accuracy, but only by 3.5 points in pair consistency, so its robustness falls from 39.3\% to 37.2\%.
It also gives the screen-time answer in 92.2\% of its errors, the highest share among the nine models.

\begin{table}[t]
  \caption{%
    \textbf{TwoclockMix.}
    \emph{Types}: how the clip relates to world time. ``Synthesized'' denotes videos desynchronized by us in one of the eight forms. ``Synchronized'' denotes the unedited source videos, which are already synchronized. ``Real'' denotes videos edited by the broadcaster or creator, with or without desynchronization.
    \emph{Questions}: the number of questions.
    \emph{Samples}: the number of training samples, with questions on real desynchronization used twice to enhance their weightage in the training set; \emph{\%}: share of samples.
  }
  \label{tab:mix}
  \centering
  \scriptsize
  \setlength{\tabcolsep}{2.3pt}
  \begin{tabular}{@{}llrrr@{\hspace{6pt}}r@{}}
    \toprule
    Source & Types & Videos & Questions & Samples & \% \\
    \midrule
    Perception Test~\cite{patraucean2023perception} & synthesized & 9,996 & 30,000 & 30,000 & 43.1 \\
    Perception Test & synchronized & 3,223 & 14,882 & 14,882 & 21.4 \\
    SoccerNet~\cite{giancola2018soccernet,deliege2021soccernetv2} & real & 2,421 & 7,048 & 14,096 & 20.3 \\
    OpenTTGames~\cite{voeikov2020ttnet} & synthesized & 165 & 628 & 628 & 0.9 \\
    Breakfast~\cite{kuehne2014language} & synthesized & 635 & 2,525 & 2,525 & 3.6 \\
    EPIC-KITCHENS-100~\cite{damen2022rescaling} & synthesized & 656 & 2,622 & 2,622 & 3.8 \\
    MEVA~\cite{corona2021meva} & synthesized & 1,688 & 3,000 & 3,000 & 4.3 \\
    SAR-RARP50~\cite{psychogyios2023sar} & synthesized & 133 & 525 & 525 & 0.8 \\
    SponsorBlock~\cite{sponsorblock} & real & 203 & 642 & 1,284 & 1.8 \\
    \midrule
    \textbf{Total} & & \textbf{19,120} & \textbf{61,872} & \textbf{69,562} & \textbf{100} \\
    \bottomrule
  \end{tabular}
\end{table}

Since pretrained models lack this ability, we build TwoclockMix: 61,872 questions on 19,120 videos that yield 69,562 samples (\cref{tab:mix}).
Each sample is a triple $(V,q,y)$ of video, question and world-time answer.
Synthesized desynchronization supplies 56.5\% of samples, real 22.1\% and synchronized Perception Test counterparts 21.4\%.
No training video appears in a test set.

%% file: arxiv/sec/5_dtr.tex
\section{Method: Dual-Time Representation}
\label{sec:dtr}

To tackle the screen-clock shortcut, we propose Dual-Time Representation (DTR), a training method whose target puts a chain of thought, written as an event table on both clocks, before the answer.
Writing the table first makes the model work out where every occurrence sits in screen time and world time, so each training sample supervises the clock map at every event and the answer follows from the table.

We compare two training methods, which start from the same triple $(V,q,y)$ and differ only in the string the model learns to emit (\cref{fig:dtr}).
The \emph{answer-only} method is the most direct: its target is the answer alone, $y^{\ast}=y$, one option letter that leaves $g$ implicit.
The \emph{DTR} target puts a chain of thought before the answer, an event table on both clocks,
{\small
\begin{align}
  y^{\ast} &= T(V)\,\Vert\,\texttt{Answer:}\;y, \label{eq:dtr}\\
  T(V) &= \big[(I_i,\, g(I_i),\, r_i,\, a_i)\big]_{i=1}^{N}, \nonumber
\end{align}}
with one row per on-screen event occurrence.
Each row holds the screen interval $I_i$, the world interval $g(I_i)$ in which the occurrence took place, a relation $r_i$ to other rows and an action $a_i$.
Relations take values such as \texttt{normal}, \texttt{replay of \#k}, \texttt{flashback}, \texttt{flash-forward of \#k} and \texttt{replay x0.5 of \#k}.

This chain of thought is designed so that the model learns to reason about time at inference instead of overfitting to the task.
An answer letter can be fit without the model ever working out when events happened.
The table comes before the answer, so the model must first write out where every occurrence sits on each clock and how it relates to the others.
The table lists all event occurrences, including those $q$ does not mention, because count and earliest questions depend on occurrences the question never names.
The world-time column, \texttt{real}, records $g(I_i)$, so each sample supervises the map at every listed occurrence, while an answer letter supervises only one consequence of $g$.
Its values come from the synthesis for synthesized clips and from the alignment of \cref{sec:data} for real ones, where a soccer replay row spans $\pm2$\,s around the annotated time of the action it shows.
The relation column makes identity explicit: \texttt{replay of \#1} says that two rows are one event in the world, which count and same-occurrence questions turn on.
It also carries the playback speed of a slowed replay.
The action column has the model name what each segment shows, so the columns together act as auxiliary tasks~\cite{caruana1997multitask} on the same visual input.
\Cref{sec:ablation} tests these roles by training with each column removed.

Nothing else changes between the two methods: architecture, trainable parameters, token-level loss and training samples are shared, and DTR adds no module.
At test time the model writes the table and then the answer, read after \texttt{Answer:}; on the benchmark DTR writes 327, 330 and 350 tokens per answer on average for Qwen3-VL-8B, Qwen3.5-9B and InternVL3.5-8B (\cref{sec:exp}), counted over all 29,194 benchmark responses with each model's own tokenizer.

%% file: arxiv/sec/6_experiments.tex
\section{Experiments}
\label{sec:exp}

\begin{table*}[t]
  \caption{%
    \textbf{Comparison of training methods} (\%).
    \emph{Zero-shot} denotes the released model without fine-tuning, \emph{answer-only} the model trained to output the answer letter alone, and \emph{DTR} the model trained to output an event table on both clocks before the answer; both methods use the same samples and settings.
    For every base model, DTR leads answer-only in clock-sensitive accuracy and robustness, has a lower share of screen-clock errors, and raises general video QA on all three benchmarks, where answer-only lowers it.
    TwoclockBench metrics as in \cref{tab:edited}; general video QA is multiple-choice accuracy on ordinary video in Perception Test~\cite{patraucean2023perception} (pretrained models: 59.8-79.4\%), Video-MME without subtitles~\cite{fu2025videomme} and MVBench~\cite{li2024mvbench}; gray subscripts give the change from zero-shot, and bold marks DTR where it is best for its base model.
  }
  \label{tab:target}
  \centering
  \scriptsize
  \renewcommand{\arraystretch}{0.88}
  \setlength{\tabcolsep}{3.5pt}
  \begin{tabular*}{\textwidth}{@{}l@{\extracolsep{\fill}}lcccccccccc@{\hspace{14pt}}}
    \toprule
    & & \multicolumn{4}{c}{TwoclockBench: desynchronized clips} & \multicolumn{3}{c}{TwoclockBench: contrast pairs} & \multicolumn{3}{c}{General video QA} \\
    \cmidrule(lr){3-6}\cmidrule(lr){7-9}\cmidrule(l){10-12}
    Base model & Method & All & \hd{Clock-\\sensitive} & \hd{Clock-\\invariant} & \hd{Screen-clock\\errors} & Synchronized & \hd{Pair\\consistency} & Robustness & \hd{Perception\\Test} & Video-MME & MVBench \\
    \midrule
    Qwen3-VL-8B & zero-shot & 51.3 & 21.5 & 77.2 & 88.1 & 76.9 & 30.2 & 39.3 & 69.9 & 68.1 & 66.7 \\
      & answer-only & 90.0\gain{+38.7} & 91.2\gain{+69.7} & 88.9\gain{+11.7} & 54.8\gain{-33.3} & 89.0\gain{+12.1} & 83.5\gain{+53.3} & 93.8\gain{+54.5} & 55.2\gain{-14.7} & 54.2\gain{-13.9} & 53.7\gain{-13.0} \\
       & DTR & \textbf{92.7}\gain{+41.4} & \textbf{94.8}\gain{+73.3} & \textbf{90.8}\gain{+13.6} & \textbf{51.4}\gain{-36.7} & \textbf{91.1}\gain{+14.2} & \textbf{89.2}\gain{+59.0} & \textbf{97.9}\gain{+58.6} & \textbf{76.5}\gain{+6.6} & \textbf{69.4}\gain{+1.3} & \textbf{67.4}\gain{+0.7} \\
    \midrule
    Qwen3.5-9B & zero-shot & 57.2 & 36.9 & 74.8 & 83.2 & 77.6 & 37.8 & 48.7 & 66.4 & 64.7 & 66.6 \\
      & answer-only & 90.1\gain{+32.9} & 89.3\gain{+52.4} & 90.8\gain{+16.0} & 67.8\gain{-15.4} & 85.6\gain{+8.0} & 80.5\gain{+42.7} & 94.0\gain{+45.3} & 52.4\gain{-14.0} & 52.3\gain{-12.4} & 51.9\gain{-14.7} \\
       & DTR & \textbf{90.9}\gain{+33.7} & \textbf{92.4}\gain{+55.5} & 89.5\gain{+14.7} & \textbf{61.0}\gain{-22.2} & 80.5\gain{+2.9} & 78.7\gain{+40.9} & \textbf{97.8}\gain{+49.1} & \textbf{71.9}\gain{+5.5} & \textbf{69.4}\gain{+4.7} & \textbf{68.4}\gain{+1.8} \\
    \midrule
    InternVL3.5-8B & zero-shot & 50.7 & 27.6 & 70.8 & 85.4 & 58.1 & 29.0 & 49.9 & 76.5 & 65.2 & 72.0 \\
      & answer-only & 88.5\gain{+37.8} & 89.7\gain{+62.1} & 87.5\gain{+16.7} & 54.8\gain{-30.6} & 91.1\gain{+33.0} & 84.2\gain{+55.2} & 92.4\gain{+42.5} & 57.6\gain{-18.9} & 57.0\gain{-8.2} & 57.2\gain{-14.8} \\
       & DTR & \textbf{91.9}\gain{+41.2} & \textbf{94.1}\gain{+66.5} & \textbf{90.0}\gain{+19.2} & \textbf{49.0}\gain{-36.4} & \textbf{91.7}\gain{+33.6} & \textbf{88.8}\gain{+59.8} & \textbf{96.8}\gain{+46.9} & \textbf{79.0}\gain{+2.5} & \textbf{65.6}\gain{+0.4} & \textbf{72.3}\gain{+0.3} \\
    \bottomrule
  \end{tabular*}
\end{table*}

\begin{figure*}[t]
  \centering
  \includegraphics[width=\textwidth]{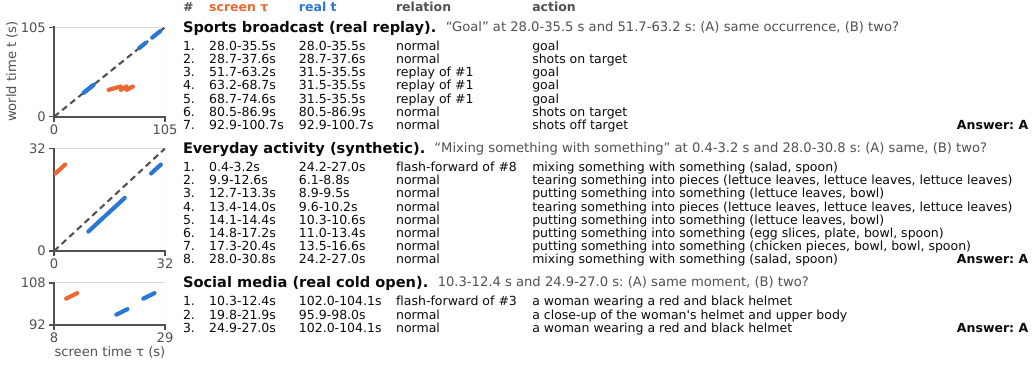}
  \caption{%
    \textbf{Visualization of DTR output.}
    Tables written by Qwen3-VL-8B with DTR on three test questions of \cref{fig:teaser} (entries as generated), with the map each table implies at left (blue: live rows, orange: re-shown); all nine pretrained models chose the screen-clock answer.
  }
  \label{fig:cases}
\end{figure*}

With the same settings, DTR teaches the world clock better than answer-only training.
It scores higher on all three base models, and its lead is largest where the two clocks disagree.
Outside the benchmark, answer-only training loses general video QA while DTR preserves and even improves it.

\paragraph{Training setup}
We fine-tune three of the models of \cref{sec:data}, Qwen3-VL-8B-Instruct, Qwen3.5-9B and InternVL3.5-8B, on TwoclockMix with each method, using identical settings and data.
We fine-tune all the parameters of language models and freeze the vision encoder and projector.
Training runs one epoch at learning rate $10^{-5}$ with cosine decay and a warm-up ratio of 0.03, a global batch of 32 (8 GPUs, 2 per GPU, 2 accumulation steps), bf16, DeepSpeed ZeRO-3, and seed 0.

\paragraph{Results on TwoclockBench}
We compare the accuracy between DTR and answer-only training method on TwoclockBench.
As shown in \Cref{tab:target},
fine-tuning raises accuracy on all questions by 32.9-38.7 points with answer-only training and by 33.7-41.4 points with DTR.
DTR exceeds answer-only on all three models by 0.8-3.4 points.
Every fine-tuned model passes the best of the nine pretrained models, which score 48.0-68.0\% (\cref{tab:edited}).
The gains are largest on clock-sensitive questions, where the two clocks disagree.
On clock-sensitive questions, accuracy rises from 21.5-36.9\% zero-shot to 89.3-91.2\% with answer-only training and to 92.4-94.8\% with DTR, gains of 52.4-69.7 and 55.5-73.3 points, and DTR scores higher for all three models.
We test each gap between two accuracies with a two-proportion $z$-test, where $z$ is the gap divided by its standard error, the amount by which the gap would change by chance on a different set of questions, and a gap with $|z|>1.96$ is significant at $p<0.05$.
DTR's lead on the 8,254 clock-sensitive questions gives $z\geq6.9$ for every model, so $p<10^{-9}$.
On clock-sensitive questions, real and synthesized clips show the same gains (\cref{tab:real}): with either method, accuracy reaches 89.8-98.3\% on real clips and 86.0-93.1\% on synthesized ones, and DTR exceeds answer-only on both kinds for every model, by 0.6-3.0 and 3.1-6.2 points.
TwoclockMix thus teaches the world clock on both kinds of clips, and DTR adds to the gain, which fits its supervision of the clock map at every occurrence.

\begin{figure}[t]
  \centering
  \includegraphics[width=\linewidth]{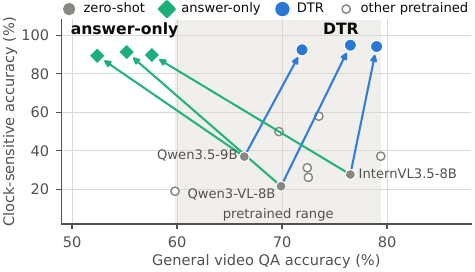}
  \caption{%
    \textbf{Clock-sensitive accuracy against general QA.}
    Axes as in \cref{tab:target}, with general QA on Perception Test; arrows run from each zero-shot model to its two fine-tuned versions, and shading marks the general QA range of the nine pretrained models.
  }
  \label{fig:results}
\end{figure}

\paragraph{Results on general video QA}
To verify whether the model forgets general video understanding, we evaluate our method on the official multiple-choice questions of Perception Test~\cite{patraucean2023perception}:
1,000 questions on 741 ordinary videos, none of which appears in training.
These videos are not desynchronized and every question is clock-invariant.
As shown in \cref{tab:target,fig:results},
DTR raises accuracy on all three models, by 2.5-6.6 points, while answer-only training lowers accuracy by 14.0-18.9 points. This shows that DTR learns the world clock without sacrificing general video QA, whereas answer-only training loses general video QA even though TwoclockMix holds 14,882 synchronized samples from Perception Test itself.

The gain is not limited to Perception Test.
On Video-MME~\cite{fu2025videomme} without subtitles (2,700 questions) and MVBench~\cite{li2024mvbench} (4,000 questions), DTR scores above zero-shot for every model, by 0.4-4.7 and 0.3-1.8 points, while answer-only training lowers accuracy by 8.2-13.9 and 13.0-14.8 points (\cref{tab:target}).
Over the three benchmarks, the answer-only losses give $|z|\geq6.2$ and the gaps between the two methods give $z\geq6.5$, so each of these gaps has $p<10^{-9}$.
The loss under answer-only training matches the forgetting reported for full language-model tuning on images: on Perception Test it is 14.0-18.9 points, against 16.56 points at learning rate $10^{-5}$~\cite{li2026finetuning} and 23.3 points on held-out tasks~\cite{zhu2026teach}.
Image studies limit such losses by restricting the trainable parameters, lowering the learning rate or adding general data~\cite{li2026finetuning,zhu2026teach}.
DTR changes none of the three, and general QA still rises.
This fits the form of the two targets.
Answer-only places all supervision on a short answer, the condition in which Zhu \etal observe a shift in the output token distribution~\cite{zhu2026teach}.
DTR's chain of thought instead has the model reason about the content and timing of every event occurrence before it answers.
The column ablation in \cref{sec:ablation} supports this reading: on Qwen3-VL-8B, every reduced table that we train stays close to or above zero-shot on all three benchmarks (\cref{tab:ablation}).

\section{Analysis}
\label{sec:ablation}

Here we show that the gains sit on clock-sensitive questions and do not come from avoiding screen-time answers, that the world-time column of the event table carries most of DTR's lead over answer-only training, and that DTR's tables can be checked against the video.

\paragraph{Detailed analysis of the gains on TwoclockBench}
The clock-sensitive gains come with the screen-time answer becoming rare: Qwen3-VL-8B gives it on 5,706 of its 6,478 wrong clock-sensitive answers zero-shot, on 398 of 726 after answer-only training and on 220 of 428 after DTR, and every fine-tuned model has fewer than 900 wrong clock-sensitive answers.
Both methods also raise clock-invariant accuracy over zero-shot (\cref{tab:target}), by 11.7-16.7 points with answer-only and 13.6-19.2 points with DTR, and they raise synchronized accuracy too.
On these questions $y_\tau$ is the correct answer, so a learned aversion to the screen-time answer would lower them and cannot explain the clock-sensitive gains.
DTR exceeds answer-only on clock-sensitive questions for all three models, by 3.6, 3.1 and 4.4 points.
Its robustness is higher by 4.1, 3.8 and 4.4 points, so it keeps more of what it solves under desynchronization.
When it errs, it falls back on the screen clock less often: screen-clock errors fall from 83.2-88.1\% of wrong clock-sensitive answers zero-shot to 54.8-67.8\% with answer-only training and to 49.0-61.0\% with DTR, the lower share on every model.
Generic reasoning does not produce these gains: Qwen3-VL-8B-Thinking, which reasons before it answers, is less robust than its Instruct sibling and gives the screen-time answer in 92.2\% of its errors (\cref{sec:data}).
DTR's chain of thought, in contrast, is a table written on both clocks.
On clock-invariant questions, where the two clocks agree, supervising $g$ has no direct bearing, and both methods stay at 87.5-90.8\%.

\begin{table*}[t]
  \caption{%
    \textbf{Ablation of the DTR} on Qwen3-VL-8B (\%).
    Rows 1-3 repeat \cref{tab:target}, and the metrics are as there.
    Rows 4-7 are trained on the same samples as DTR in row 3, and only the table in the target changes.
    Row 4 keeps world time, relation and action.
    Row 5 keeps screen time, relation and action.
    Row 6 keeps screen time, world time and action.
    Row 7 lists the actions in screen order.
  }
  \label{tab:ablation}
  \centering
  \footnotesize
  \setlength{\tabcolsep}{3.5pt}
  \begin{tabular*}{\textwidth}{@{\extracolsep{\fill}}lcccccccccc@{}}
    \toprule
    & \multicolumn{4}{c}{TwoclockBench: desynchronized clips} & \multicolumn{3}{c}{TwoclockBench: contrast pairs} & \multicolumn{3}{c}{General video QA} \\
    \cmidrule(lr){2-5}\cmidrule(lr){6-8}\cmidrule(l){9-11}
    \makebox[1em][l]{\#}Method & All & \hd{Clock-\\sensitive} & \hd{Clock-\\invariant} & \hd{Screen-clock\\errors} & Synchronized & \hd{Pair\\consistency} & Robustness & \hd{Perception\\Test} & Video-MME & MVBench \\
    \midrule
    \makebox[1em][l]{1}zero-shot & 51.3 & 21.5 & 77.2 & 88.1 & 76.9 & 30.2 & 39.3 & 69.9 & 68.1 & 66.7 \\
    \makebox[1em][l]{2}answer-only & 90.0 & 91.2 & 88.9 & 54.8 & 89.0 & 83.5 & 93.8 & 55.2 & 54.2 & 53.7 \\
    \makebox[1em][l]{3}DTR & 92.7 & 94.8 & 90.8 & 51.4 & 91.1 & 89.2 & 97.9 & 76.5 & 69.4 & 67.4 \\
    \midrule
    \multicolumn{11}{@{}l}{\makebox[1em][l]{}\emph{DTR module ablations}} \\
    \makebox[1em][l]{4}\quad no screen-time column & 92.4 & 94.4 & 90.6 & 54.4 & 90.8 & 88.4 & 97.4 & 75.9 & 69.1 & 66.3 \\
    \makebox[1em][l]{5}\quad no world-time column & 90.8 & 91.6 & 90.1 & 53.9 & 90.6 & 85.4 & 94.3 & 72.8 & 67.9 & 66.8 \\
    \makebox[1em][l]{6}\quad no relation column & 91.9 & 93.7 & 90.3 & 51.8 & 90.2 & 86.2 & 95.6 & 74.7 & 68.1 & 67.5 \\
    \makebox[1em][l]{7}\quad action column only & 91.3 & 92.3 & 90.5 & 53.1 & 92.5 & 89.5 & 96.8 & 73.9 & 70.2 & 67.5 \\
    \bottomrule
  \end{tabular*}
\end{table*}

\begin{figure*}[t]
  \centering
  \includegraphics[width=\textwidth]{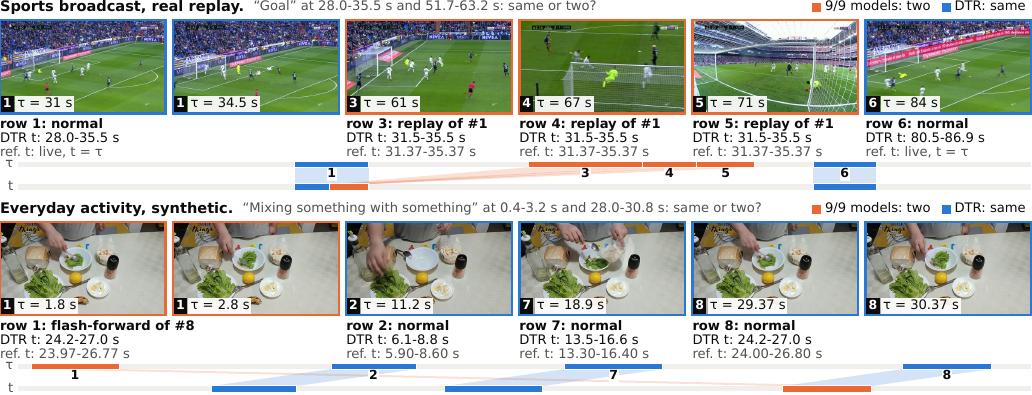}
  \caption{%
    \textbf{Two cases in detail.}
    Frames from two questions of \cref{fig:cases} grouped by table row (blue border: live, orange: re-shown), with the world interval DTR wrote and the reference (\emph{ref.}: replay annotation for the broadcast, synthesized clock map for the salad clip); ribbons link screen to world intervals.
  }
  \label{fig:detail}
\end{figure*}

\begin{figure*}[t]
  \centering
  \includegraphics[width=\textwidth]{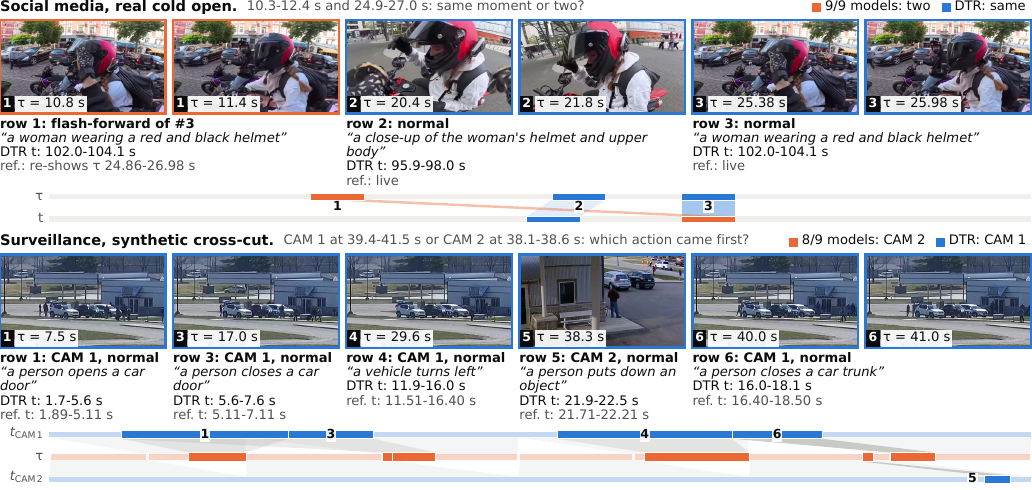}
  \caption{%
    \textbf{Two more cases in detail}, laid out as in \cref{fig:detail}.
    Frames are grouped by row of the DTR table of Qwen3-VL-8B (blue border: live, orange: re-shown), with the action DTR wrote, its world interval and the reference (\emph{ref.}: frame match for the cold open, synthesized clock map for the cross-cut).
    As in \cref{fig:teaser}, the cross-cut's ribbon links each screen segment (\textcolor{figorange}{orange}) to the world-time lane (\textcolor{figblue}{blue}) of its camera, CAM~1 above and CAM~2 below, and each row is drawn on the segments of its camera.
    Ribbons of the two clips each question names are darker, and CAM~1 frames are cropped to the parking area.
  }
  \label{fig:supp-cases}
\end{figure*}

\paragraph{Ablation of the DTR table columns}
\Cref{sec:dtr} gives each column of the DTR table a role.
The screen-time and world-time columns place every event on both clocks, the relation column links repeated events, and the action column names what happens.
To test these roles, we train four more versions of DTR on Qwen3-VL-8B with the same TwoclockMix samples, changing only the table in the target.
Three of them each remove one column (rows 4-6 of \cref{tab:ablation}), and one keeps only the actions, listed in screen order (row 7).
We compare them with the full table and with answer-only training.

Removing the world-time column (row 5) causes the largest drop on desynchronized clips.
Clock-sensitive accuracy falls from 94.8\% to 91.6\%, close to the 91.2\% of answer-only training.
The number of wrong clock-sensitive answers rises from 428 to 694, and the number of screen-time answers among them rises from 220 to 374.
Robustness falls from 97.9\% to 94.3\%.
The world-time column therefore accounts for most of the lead of DTR over answer-only training on clock-sensitive questions.

The screen-time and relation columns help when the world-time column is present, but not without it.
The table without world time keeps screen times and relations, yet it scores below the action-only table, with 91.6\% against 92.3\% on clock-sensitive questions and 94.3\% against 96.8\% in robustness.
When world time is present, removing either column lowers accuracy on desynchronized clips.
Without relations, clock-sensitive accuracy falls from 94.8\% to 93.7\% and robustness from 97.9\% to 95.6\%.
Without screen time, all ten metrics become worse, and more of the remaining errors follow the screen clock: among the wrong clock-sensitive answers, the share of screen-time answers rises from 51.4\% to 54.4\%, close to the 54.8\% of answer-only training.

On general video QA, the benefit comes from writing a table before the answer, whichever columns the table holds.
All four reduced tables stay close to or above zero-shot on the three benchmarks, for example 72.8-75.9\% on Perception Test against 69.9\%, while answer-only training loses 13.0-14.7 points on the same benchmarks.
Since all versions are trained on the same samples, this loss comes from training on the answer alone, and a table before the answer avoids it.
The full table gives the highest Perception Test score, 76.5\%.

Taken together, the columns play different roles.
The action column alone already outperforms answer-only training on all ten metrics, and it reaches 92.5\% on synchronized clips, where the two clocks agree.
The clock and relation columns then raise accuracy on the questions where the two clocks disagree.
With all four columns, DTR has the highest clock-sensitive accuracy, the lowest share of screen-clock errors and the highest robustness in \cref{tab:ablation}.

\paragraph{Event tables written by DTR, checked against the footage}
In each table of \cref{fig:cases}, a row that re-shows an event links to that event's row and returns to its world time, for a broadcaster's replay, a synthesized flash-forward and a creator's cold open alike.
A reader can therefore trace each answer to specific rows.
\Cref{fig:detail} follows two of these tables through the footage.
The broadcast shows a goal live at 28.0-35.5\,s and replays it three times after the goal has counted, so the scoreboard reads 2-0 live and 2-1 in the replays, and all nine pretrained models answer two goals.
DTR writes the replays as three rows with boundaries within 0.5\,s of the annotated ones and world intervals within 0.13\,s of the annotated 4\,s window, and keeps the later shot on target at 80.5-86.9\,s as a separate event.
The salad clip opens with a 3.6\,s excerpt from later in the preparation, then plays from the start, so one mixing appears at 0.4-3.2\,s and at 28.0-30.8\,s.
All nine pretrained models answer two occurrences.
The table marks the opening row as a flash-forward of row 8 and lists the steps in between in world order, from tearing the lettuce to adding egg slices and chicken.
All eight rows lie within 0.23\,s of the map we applied, which the model never sees.

\Cref{fig:supp-cases} shows two more cases in detail: a creator's cold open and a synthesized cross-cut between two cameras.
The vlog opens with a preview of later moments and asks whether a clip from that preview and a clip from the body show one moment.
DTR writes the preview clip as a flash-forward of row 3 and gives both rows the same world interval, while all nine pretrained models answer two moments.
For this clip, the reference is the frame match that links the preview to the body, which confirms that the two rows show one moment.
The surveillance clip cuts back and forth between two cameras that record the same 23 s and asks which of two actions came first.
CAM~2's action is shown first, at 38.1 s, and happened later, at 21.71-22.21 s of world time, while CAM~1's is shown at 39.4 s and happened at 16.40-18.50 s.
DTR keeps the events of both cameras on one world clock, within 0.5 s of the clock map on all six rows, and answers CAM~1, against eight of the nine pretrained models.

%% file: arxiv/sec/8_conclusion.tex
\section{Conclusion}
\label{sec:conclusion}

A video carries two clocks, and recent open-source vision-language models cannot tell them apart.
In this paper, we identify the task of temporally desynchronized video understanding and build TwoclockBench and TwoclockMix to fill the gaps in evaluating and in learning to recover world time from video, respectively.
On TwoclockBench, the nine models we test answer clock-invariant questions far better than clock-sensitive ones, mostly give the screen-time answer when they err, and lose 46.1-78.2\% of the clock-sensitive questions they solve once the clip is desynchronized.
To solve the problem, we propose Dual-Time Representation (DTR), which adds a chain of thought to the training target so that the model reasons about time at inference.
DTR raises benchmark accuracy from 50.7-57.2\% to 90.9-92.7\%.
Answer-only training also learns the world clock but loses 8.2-18.9 points on three general video QA benchmarks, whereas DTR leads it by 3.1-4.4 points on clock-sensitive questions, gains 0.3-6.6 points on general video QA and writes a table a reader can inspect.

%% file: main.bib
@inproceedings{patraucean2023perception,
  title     = {Perception Test: A Diagnostic Benchmark for Multimodal Video Models},
  author    = {P{\u{a}}tr{\u{a}}ucean, Viorica and Smaira, Lucas and Gupta, Ankush and Recasens, Adri{\`a} and Markeeva, Larisa and Banarse, Dylan and Koppula, Skanda and Heyward, Joseph and others},
  booktitle = {Adv. Neural Inform. Process. Syst.},
  year      = {2023}
}

@inproceedings{fu2025videomme,
  title     = {Video-{MME}: The First-Ever Comprehensive Evaluation Benchmark of Multi-Modal {LLMs} in Video Analysis},
  author    = {Fu, Chaoyou and Dai, Yuhan and Luo, Yongdong and Li, Lei and Ren, Shuhuai and Zhang, Renrui and Wang, Zihan and others},
  booktitle = {IEEE Conf. Comput. Vis. Pattern Recog.},
  pages     = {24108--24118},
  year      = {2025}
}

@inproceedings{li2024mvbench,
  title     = {{MVBench}: A Comprehensive Multi-Modal Video Understanding Benchmark},
  author    = {Li, Kunchang and Wang, Yali and He, Yinan and Li, Yizhuo and Wang, Yi and Liu, Yi and Wang, Zun and Xu, Jilan and others},
  booktitle = {IEEE Conf. Comput. Vis. Pattern Recog.},
  pages     = {22195--22206},
  year      = {2024}
}

@inproceedings{xiao2021nextqa,
  title     = {{NExT-QA}: Next Phase of Question-Answering to Explaining Temporal Actions},
  author    = {Xiao, Junbin and Shang, Xindi and Yao, Angela and Chua, Tat-Seng},
  booktitle = {IEEE Conf. Comput. Vis. Pattern Recog.},
  pages     = {9772--9781},
  year      = {2021}
}

@inproceedings{chen2024rextime,
  title     = {{ReXTime}: A Benchmark Suite for Reasoning-Across-Time in Videos},
  author    = {Chen, Jr-Jen and Liao, Yu-Chien and Lin, Hsi-Che and Yu, Yu-Chu and Chen, Yen-Chun and Wang, Yu-Chiang Frank},
  booktitle = {Adv. Neural Inform. Process. Syst.},
  year      = {2024}
}

@inproceedings{liu2024tempcompass,
  title     = {{TempCompass}: Do Video {LLMs} Really Understand Videos?},
  author    = {Liu, Yuanxin and Li, Shicheng and Liu, Yi and Wang, Yuxiang and Ren, Shuhuai and Li, Lei and Chen, Sishuo and Sun, Xu and Hou, Lu},
  booktitle = {Findings Assoc. Comput. Linguist.},
  pages     = {8731--8772},
  year      = {2024}
}

@article{cores2024lost,
  title   = {Lost in Time: A New Temporal Benchmark for {VideoLLMs}},
  author  = {Cores, Daniel and Dorkenwald, Michael and Mucientes, Manuel and Snoek, Cees G. M. and Asano, Yuki M.},
  journal = {arXiv preprint arXiv:2410.07752},
  year    = {2024}
}

@inproceedings{shangguan2025tomato,
  title     = {{TOMATO}: Assessing Visual Temporal Reasoning Capabilities in Multimodal Foundation Models},
  author    = {Shangguan, Ziyao and Li, Chuhan and Ding, Yuxuan and Zheng, Yanan and Zhao, Yilun and Fitzgerald, Tesca and Cohan, Arman},
  booktitle = {Int. Conf. Learn. Represent.},
  year      = {2025}
}

@inproceedings{xue2025seeing,
  title     = {Seeing the Arrow of Time in Large Multimodal Models},
  author    = {Xue, Zihui and Luo, Mi and Grauman, Kristen},
  booktitle = {Adv. Neural Inform. Process. Syst.},
  year      = {2025}
}

@inproceedings{matta2025which,
    title = "Which Way Does Time Flow? A Psychophysics-Grounded Evaluation for Vision-Language Models",
    author = "Matta, Shiho  and
      Kanashiro Pereira, Lis  and
      Han, Peitao  and
      Kitazawa, Shigeru  and
      Cheng, Fei",
    editor = "Piperidis, Stelios  and
      Bel, N{\'u}ria  and
      van den Heuvel, Henk  and
      Ide, Nancy  and
      Krek, Simon  and
      Toral, Antonio",
    booktitle = "Proceedings of the Fifteenth Language Resources and Evaluation Conference",
    month = may,
    year = "2026",
    address = "Palma de Mallorca, Spain",
    publisher = "ELRA Language Resource Association",
    url = "https://aclanthology.org/2026.lrec-1.742/",
    doi = "10.63317/58hxjifrhvw7",
    pages = "9449--9459"
}

@inproceedings{upadhyay2026time,
  title     = {Time Blindness: Why Video-Language Models Can't See What Humans Can?},
  author    = {Upadhyay, Ujjwal and Ranjan, Mukul and Shen, Zhiqiang and Elhoseiny, Mohamed},
  booktitle = {IEEE Conf. Comput. Vis. Pattern Recog.},
  year      = {2026}
}

@article{li2026timeblind,
  title   = {{TimeBlind}: A Spatio-Temporal Compositionality Benchmark for Video {LLMs}},
  author  = {Li, Baiqi and Zhao, Kangyi and Zhang, Ce and Mitra, Chancharik and Nyandwi, Jean de Dieu and Bertasius, Gedas},
  journal = {arXiv preprint arXiv:2602.00288},
  year    = {2026}
}

@inproceedings{bagad2023test,
  title     = {Test of Time: Instilling Video-Language Models with a Sense of Time},
  author    = {Bagad, Piyush and Tapaswi, Makarand and Snoek, Cees G. M.},
  booktitle = {IEEE Conf. Comput. Vis. Pattern Recog.},
  year      = {2023}
}

@inproceedings{cheng2026vstar,
  title     = {{V-STaR}: Benchmarking {Video-LLMs} on Video Spatio-Temporal Reasoning},
  author    = {Cheng, Zixu and Hu, Jian and Liu, Ziquan and Si, Chenyang and Li, Wei and Gong, Shaogang},
  booktitle = {Findings IEEE Conf. Comput. Vis. Pattern Recog.},
  year      = {2026}
}

@article{kwan2026videommelogical,
  title   = {{Video-MME-Logical}: A Controlled Diagnostic Benchmark for Video Temporal-Logical Reasoning},
  author  = {Kwan, Hohin and Li, Hongyu and Zhang, Ray and Zhang, Manyuan and Kong, Xianghao and Rao, Anyi and Xie, Jiahao and Liu, Si},
  journal = {arXiv preprint arXiv:2606.27828},
  year    = {2026}
}

@article{shi2025causality,
  title   = {Causality Matters: How Temporal Information Emerges in Video Language Models},
  author  = {Shi, Yumeng and Long, Quanyu and Wu, Yin and Wang, Wenya},
  journal = {arXiv preprint arXiv:2508.11576},
  year    = {2025}
}

@inproceedings{deng2026vebench,
  title     = {{VEBench}: Benchmarking Large Multimodal Models for Real-World Video Editing},
  author    = {Deng, Andong and Du, Dawei and Chen, Zhenfang and Zhong, Wen and Chen, Fan and Chen, Guang and Kuo, Chia-Wen and Wen, Longyin and Chen, Chen and Zhu, Sijie},
  booktitle = {Findings IEEE Conf. Comput. Vis. Pattern Recog.},
  year      = {2026}
}

@inproceedings{li2025veubench,
  title     = {{VEU-Bench}: Towards Comprehensive Understanding of Video Editing},
  author    = {Li, Bozheng and Wu, Yongliang and Lu, Yi and Yu, Jiashuo and Tang, Licheng and Cao, Jiawang and Zhu, Wenqing and Sun, Yuyang and others},
  booktitle = {IEEE Conf. Comput. Vis. Pattern Recog.},
  pages     = {13671--13680},
  year      = {2025}
}

@inproceedings{pardo2022moviecuts,
  title     = {{MovieCuts}: A New Dataset and Benchmark for Cut Type Recognition},
  author    = {Pardo, Alejandro and Caba Heilbron, Fabian and Le{\'o}n Alc{\'a}zar, Juan and Thabet, Ali and Ghanem, Bernard},
  booktitle = {Eur. Conf. Comput. Vis.},
  pages     = {668--685},
  year      = {2022}
}

@inproceedings{pardo2021learning,
  title     = {Learning to Cut by Watching Movies},
  author    = {Pardo, Alejandro and Caba Heilbron, Fabian and Le{\'o}n Alc{\'a}zar, Juan and Thabet, Ali and Ghanem, Bernard},
  booktitle = {Int. Conf. Comput. Vis.},
  pages     = {6838--6848},
  year      = {2021}
}

@inproceedings{zhu2026mmrv,
  title     = {{MMR-V}: What's Left Unsaid? {A} Benchmark for Multimodal Deep Reasoning in Videos},
  author    = {Zhu, Kejian and Jin, Zhuoran and Yuan, Hongbang and Li, Jiachun and Tu, Shangqing and Cao, Pengfei and Chen, Yubo and Liu, Kang and Zhao, Jun},
  booktitle = {Int. Conf. Learn. Represent.},
  year      = {2026}
}

@inproceedings{asgarov2026nest,
  title     = {{NEST}: Narrative Event Structures in Time for Long Video Understanding},
  author    = {Asgarov, Ali and Narasimhan, Kaushik and Sarker, Najibul Haque and Alomari, Hani and Tang, Chia-Wei and Sivakumar, Anushka and Hakim, Zaber Ibn Abdul and Mallampati, Shaurya and Thomas, Chris},
  booktitle = {Conf. Empirical Methods Nat. Lang. Process.},
  year      = {2026}
}

@article{ha2026narrativetrack,
  title   = {{NarrativeTrack}: Evaluating Entity-Centric Reasoning for Narrative Understanding},
  author  = {Ha, Hyeonjeong and Ge, Jinjin and Feng, Bo and Ma, Kaixin and Chakraborty, Gargi},
  journal = {arXiv preprint arXiv:2601.01095},
  year    = {2026}
}

@inproceedings{tapaswi2016movieqa,
  title     = {{MovieQA}: Understanding Stories in Movies through Question-Answering},
  author    = {Tapaswi, Makarand and Zhu, Yukun and Stiefelhagen, Rainer and Torralba, Antonio and Urtasun, Raquel and Fidler, Sanja},
  booktitle = {IEEE Conf. Comput. Vis. Pattern Recog.},
  pages     = {4631--4640},
  year      = {2016}
}

@article{wang2023moviepuzzle,
  title   = {{MoviePuzzle}: Visual Narrative Reasoning through Multimodal Order Learning},
  author  = {Wang, Jianghui and Wang, Yuxuan and Zhao, Dongyan and Zheng, Zilong},
  journal = {arXiv preprint arXiv:2306.02252},
  year    = {2023}
}

@inproceedings{pickup2014seeing,
  title     = {Seeing the Arrow of Time},
  author    = {Pickup, Lyndsey C. and Pan, Zheng and Wei, Donglai and Shih, YiChang and Zhang, Changshui and Zisserman, Andrew and Sch{\"o}lkopf, Bernhard and Freeman, William T.},
  booktitle = {IEEE Conf. Comput. Vis. Pattern Recog.},
  pages     = {2043--2050},
  year      = {2014}
}

@inproceedings{wei2018learning,
  title     = {Learning and Using the Arrow of Time},
  author    = {Wei, Donglai and Lim, Joseph J. and Zisserman, Andrew and Freeman, William T.},
  booktitle = {IEEE Conf. Comput. Vis. Pattern Recog.},
  pages     = {8052--8060},
  year      = {2018}
}

@inproceedings{misra2016shuffle,
  title     = {Shuffle and Learn: Unsupervised Learning Using Temporal Order Verification},
  author    = {Misra, Ishan and Zitnick, C. Lawrence and Hebert, Martial},
  booktitle = {Eur. Conf. Comput. Vis.},
  pages     = {527--544},
  year      = {2016}
}

@inproceedings{benaim2020speednet,
  title     = {{SpeedNet}: Learning the Speediness in Videos},
  author    = {Benaim, Sagie and Ephrat, Ariel and Lang, Oran and Mosseri, Inbar and Freeman, William T. and Rubinstein, Michael and Irani, Michal and Dekel, Tali},
  booktitle = {IEEE Conf. Comput. Vis. Pattern Recog.},
  pages     = {9919--9928},
  year      = {2020}
}

@article{wu2026seeing,
  title   = {Seeing Fast and Slow: Learning the Flow of Time in Videos},
  author  = {Wu, Yen-Siang and Luo, Rundong and Zhu, Jingsen and Tu, Tao and Farhadi, Ali and Wallingford, Matthew and Wang, Yu-Chiang Frank and Marschner, Steve and Ma, Wei-Chiu},
  journal = {arXiv preprint arXiv:2604.21931},
  year    = {2026}
}

@inproceedings{cheng2026tempura,
  title     = {{TEMPURA}: Temporal Event Masked Prediction and Understanding for Reasoning in Action},
  author    = {Cheng, Jen-Hao and Peng, Yi-Hao and Zhou, Huapeng and Wang, Vivian and Wang, Huayu and Huang, Hsiang-Wei and Chai, Wenhao and Liu, Hou-I and Chen, Kuang-Ming and Yang, Cheng-Yen and Chen, Yi-Ling and Vineet, Vibhav and Cai, Qin and Hwang, Jenq-Neng},
  booktitle = {Conf. Lang. Model.},
  year      = {2026}
}

@article{zhang2026eventlens,
  title   = {{EventLens}: Event-Structure Reinforcement Learning for Video Understanding},
  author  = {Zhang, Guowen and Xu, Boshen and Yue, Zihao and Wang, Ziheng and Liu, Xiaokun and Tao, Xin and Qin, Wenyu and Wan, Pengfei and Jin, Qin},
  journal = {arXiv preprint arXiv:2610.16172},
  year    = {2026}
}

@inproceedings{wei2022chain,
  title     = {Chain-of-Thought Prompting Elicits Reasoning in Large Language Models},
  author    = {Wei, Jason and Wang, Xuezhi and Schuurmans, Dale and Bosma, Maarten and Ichter, Brian and Xia, Fei and Chi, Ed and Le, Quoc V. and Zhou, Denny},
  booktitle = {Adv. Neural Inform. Process. Syst.},
  year      = {2022}
}

@inproceedings{mitra2024compositional,
  title     = {Compositional Chain-of-Thought Prompting for Large Multimodal Models},
  author    = {Mitra, Chancharik and Huang, Brandon and Darrell, Trevor and Herzig, Roei},
  booktitle = {IEEE Conf. Comput. Vis. Pattern Recog.},
  pages     = {14420--14431},
  year      = {2024}
}

@inproceedings{fei2024video,
  title     = {Video-of-Thought: Step-by-Step Video Reasoning from Perception to Cognition},
  author    = {Fei, Hao and Wu, Shengqiong and Ji, Wei and Zhang, Hanwang and Zhang, Meishan and Lee, Mong-Li and Hsu, Wynne},
  booktitle = {Int. Conf. Mach. Learn.},
  year      = {2024}
}

@inproceedings{krishna2017dense,
  title     = {Dense-Captioning Events in Videos},
  author    = {Krishna, Ranjay and Hata, Kenji and Ren, Frederic and Fei-Fei, Li and Niebles, Juan Carlos},
  booktitle = {Int. Conf. Comput. Vis.},
  pages     = {706--715},
  year      = {2017}
}

@inproceedings{yang2023vid2seq,
  title     = {{Vid2Seq}: Large-Scale Pretraining of a Visual Language Model for Dense Video Captioning},
  author    = {Yang, Antoine and Nagrani, Arsha and Seo, Paul Hongsuck and Miech, Antoine and Pont-Tuset, Jordi and Laptev, Ivan and Sivic, Josef and Schmid, Cordelia},
  booktitle = {IEEE Conf. Comput. Vis. Pattern Recog.},
  pages     = {10714--10726},
  year      = {2023}
}

@inproceedings{huang2024vtimellm,
  title     = {{VTimeLLM}: Empower {LLM} to Grasp Video Moments},
  author    = {Huang, Bin and Wang, Xin and Chen, Hong and Song, Zihan and Zhu, Wenwu},
  booktitle = {IEEE Conf. Comput. Vis. Pattern Recog.},
  pages     = {14271--14280},
  year      = {2024}
}

@inproceedings{guo2025trace,
  title     = {{TRACE}: Temporal Grounding Video {LLM} via Causal Event Modeling},
  author    = {Guo, Yongxin and Liu, Jingyu and Li, Mingda and Liu, Qingbin and Chen, Xi and Tang, Xiaoying},
  booktitle = {Int. Conf. Learn. Represent.},
  year      = {2025}
}

@inproceedings{lee2026vikey,
  title     = {{ViKey}: Enhancing Temporal Understanding in Videos via Visual Prompting},
  author    = {Lee, Yeonkyung and Ju, Dayun and Kim, Youngmin and Kang, Seil and Hwang, Seong Jae},
  booktitle = {IEEE Conf. Comput. Vis. Pattern Recog.},
  year      = {2026}
}

@inproceedings{geirhos2019imagenet,
  title     = {{ImageNet}-Trained {CNNs} Are Biased Towards Texture; Increasing Shape Bias Improves Accuracy and Robustness},
  author    = {Geirhos, Robert and Rubisch, Patricia and Michaelis, Claudio and Bethge, Matthias and Wichmann, Felix A. and Brendel, Wieland},
  booktitle = {Int. Conf. Learn. Represent.},
  year      = {2019}
}

@article{geirhos2020shortcut,
  title   = {Shortcut Learning in Deep Neural Networks},
  author  = {Geirhos, Robert and Jacobsen, J{\"o}rn-Henrik and Michaelis, Claudio and Zemel, Richard and Brendel, Wieland and Bethge, Matthias and Wichmann, Felix A.},
  journal = {Nature Machine Intelligence},
  volume  = {2},
  number  = {11},
  pages   = {665--673},
  year    = {2020}
}

@inproceedings{gardner2020evaluating,
  title     = {Evaluating Models' Local Decision Boundaries via Contrast Sets},
  author    = {Gardner, Matt and Artzi, Yoav and Basmov, Victoria and Berant, Jonathan and Bogin, Ben and Chen, Sihao and Dasigi, Pradeep and Dua, Dheeru and others},
  booktitle = {Findings Conf. Empirical Methods Nat. Lang. Process.},
  pages     = {1307--1323},
  year      = {2020}
}

@inproceedings{agrawal2018dont,
  title     = {Don't Just Assume; Look and Answer: Overcoming Priors for Visual Question Answering},
  author    = {Agrawal, Aishwarya and Batra, Dhruv and Parikh, Devi and Kembhavi, Aniruddha},
  booktitle = {IEEE Conf. Comput. Vis. Pattern Recog.},
  pages     = {4971--4980},
  year      = {2018}
}

@inproceedings{zhai2024investigating,
  title     = {Investigating the Catastrophic Forgetting in Multimodal Large Language Model Fine-Tuning},
  author    = {Zhai, Yuexiang and Tong, Shengbang and Li, Xiao and Cai, Mu and Qu, Qing and Lee, Yong Jae and Ma, Yi},
  booktitle = {Conf. Parsimony Learn.},
  year      = {2024}
}

@inproceedings{zhu2024model,
  title     = {Model Tailor: Mitigating Catastrophic Forgetting in Multi-Modal Large Language Models},
  author    = {Zhu, Didi and Sun, Zhongyi and Li, Zexi and Shen, Tao and Yan, Ke and Ding, Shouhong and Kuang, Kun and Wu, Chao},
  booktitle = {Int. Conf. Mach. Learn.},
  year      = {2024}
}

@inproceedings{zhu2026teach,
  title     = {How to Teach Large Multimodal Models New Skills},
  author    = {Zhu, Zhen and Gong, Yiming and Xiao, Yao and Liu, Yaoyao and Hoiem, Derek},
  booktitle = {Eur. Conf. Comput. Vis.},
  year      = {2026}
}

@article{li2026finetuning,
  title   = {Fine-tuning {MLLMs} Without Forgetting Is Easier Than You Think},
  author  = {Li, He and Zhang, Yuhui and Wang, Xiaohan and Lyu, Kaifeng and Yeung-Levy, Serena},
  journal = {arXiv preprint arXiv:2603.14493},
  year    = {2026}
}

@article{kirkpatrick2017overcoming,
  title   = {Overcoming Catastrophic Forgetting in Neural Networks},
  author  = {Kirkpatrick, James and Pascanu, Razvan and Rabinowitz, Neil and Veness, Joel and Desjardins, Guillaume and Rusu, Andrei A. and Milan, Kieran and Quan, John and others},
  journal = {Proceedings of the National Academy of Sciences},
  volume  = {114},
  number  = {13},
  pages   = {3521--3526},
  year    = {2017}
}

@article{caruana1997multitask,
  title   = {Multitask Learning},
  author  = {Caruana, Rich},
  journal = {Machine Learning},
  volume  = {28},
  number  = {1},
  pages   = {41--75},
  year    = {1997}
}

@book{genette1980narrative,
  title     = {Narrative Discourse: An Essay in Method},
  author    = {Genette, G{\'e}rard},
  publisher = {Cornell University Press},
  year      = {1980}
}

@book{bordwell1985narration,
  title     = {Narration in the Fiction Film},
  author    = {Bordwell, David},
  publisher = {University of Wisconsin Press},
  year      = {1985}
}

@article{smith2012attentional,
  title   = {The Attentional Theory of Cinematic Continuity},
  author  = {Smith, Tim J.},
  journal = {Projections},
  volume  = {6},
  number  = {1},
  pages   = {1--27},
  year    = {2012}
}

@article{schwan2010watching,
  title   = {Watching Film for the First Time: How Adult Viewers Interpret Perceptual Discontinuities in Film},
  author  = {Schwan, Stephan and Ildirar, Sermin},
  journal = {Psychological Science},
  volume  = {21},
  number  = {7},
  pages   = {970--976},
  year    = {2010}
}

@inproceedings{giancola2018soccernet,
  title     = {{SoccerNet}: A Scalable Dataset for Action Spotting in Soccer Videos},
  author    = {Giancola, Silvio and Amine, Mohieddine and Dghaily, Tarek and Ghanem, Bernard},
  booktitle = {IEEE Conf. Comput. Vis. Pattern Recog. Worksh.},
  year      = {2018}
}

@inproceedings{deliege2021soccernetv2,
  title     = {{SoccerNet-v2}: A Dataset and Benchmarks for Holistic Understanding of Broadcast Soccer Videos},
  author    = {Deli{\`e}ge, Adrien and Cioppa, Anthony and Giancola, Silvio and Seikavandi, Meisam J. and Dueholm, Jacob V. and Nasrollahi, Kamal and Ghanem, Bernard and Moeslund, Thomas B. and Van Droogenbroeck, Marc},
  booktitle = {IEEE Conf. Comput. Vis. Pattern Recog. Worksh.},
  pages     = {4503--4514},
  year      = {2021}
}

@inproceedings{held2023vars,
  title     = {{VARS}: Video Assistant Referee System for Automated Soccer Decision Making from Multiple Views},
  author    = {Held, Jan and Cioppa, Anthony and Giancola, Silvio and Hamdi, Abdullah and Ghanem, Bernard and Van Droogenbroeck, Marc},
  booktitle = {IEEE Conf. Comput. Vis. Pattern Recog. Worksh.},
  pages     = {5086--5097},
  year      = {2023}
}

@inproceedings{voeikov2020ttnet,
  title     = {{TTNet}: Real-Time Temporal and Spatial Video Analysis of Table Tennis},
  author    = {Voeikov, Roman and Falaleev, Nikolay and Baikulov, Ruslan},
  booktitle = {IEEE Conf. Comput. Vis. Pattern Recog. Worksh.},
  pages     = {3866--3874},
  year      = {2020}
}

@inproceedings{kuehne2014language,
  title     = {The Language of Actions: Recovering the Syntax and Semantics of Goal-Directed Human Activities},
  author    = {Kuehne, Hilde and Arslan, Ali and Serre, Thomas},
  booktitle = {IEEE Conf. Comput. Vis. Pattern Recog.},
  pages     = {780--787},
  year      = {2014}
}

@article{damen2022rescaling,
  title   = {Rescaling Egocentric Vision: Collection, Pipeline and Challenges for {EPIC-KITCHENS-100}},
  author  = {Damen, Dima and Doughty, Hazel and Farinella, Giovanni Maria and Furnari, Antonino and Kazakos, Evangelos and Ma, Jian and Moltisanti, Davide and Munro, Jonathan and Perrett, Toby and Price, Will and Wray, Michael},
  journal = {Int. J. Comput. Vis.},
  volume  = {130},
  number  = {1},
  pages   = {33--55},
  year    = {2022}
}

@inproceedings{corona2021meva,
  title     = {{MEVA}: A Large-Scale Multiview, Multimodal Video Dataset for Activity Detection},
  author    = {Corona, Kellie and Osterdahl, Katie and Collins, Roderic and Hoogs, Anthony},
  booktitle = {IEEE Winter Conf. Appl. Comput. Vis.},
  pages     = {1059--1067},
  year      = {2021}
}

@article{psychogyios2023sar,
  title   = {{SAR-RARP50}: Segmentation of Surgical Instrumentation and Action Recognition on Robot-Assisted Radical Prostatectomy Challenge},
  author  = {Psychogyios, Dimitrios and Colleoni, Emanuele and Van Amsterdam, Beatrice and others},
  journal = {arXiv preprint arXiv:2401.00496},
  year    = {2023}
}

@article{maierhein2017surgical,
  title   = {Surgical Data Science for Next-Generation Interventions},
  author  = {Maier-Hein, Lena and Vedula, S. Swaroop and Speidel, Stefanie and Navab, Nassir and Kikinis, Ron and Park, Adrian and Eisenmann, Matthias and Feussner, Hubertus and others},
  journal = {Nature Biomedical Engineering},
  volume  = {1},
  number  = {9},
  pages   = {691--696},
  year    = {2017}
}

@misc{sponsorblock,
  title        = {{SponsorBlock}: Crowdsourced Video Segment Labels, including the Preview/Recap Category},
  author       = {{SponsorBlock contributors}},
  howpublished = {\url{https://sponsor.ajay.app}},
  note         = {Accessed 2026},
  year         = {2026}
}

@article{bai2025qwen3vl,
  title   = {{Qwen3-VL} Technical Report},
  author  = {Bai, Shuai and Cai, Yuxuan and Chen, Ruizhe and Chen, Keqin and Chen, Xionghui and Cheng, Zesen and Deng, Lianghao and Ding, Wei and others},
  journal = {arXiv preprint arXiv:2511.21631},
  year    = {2025}
}

@misc{qwen35,
  title        = {{Qwen3.5} Small Model Series},
  author       = {{Qwen Team}},
  howpublished = {Model release, \url{https://huggingface.co/Qwen/Qwen3.5-9B}},
  year         = {2026}
}

@misc{qwen36,
  title        = {{Qwen3.6-27B}: Flagship-Level Coding in a 27B Dense Model},
  author       = {{Qwen Team}},
  howpublished = {\url{https://qwen.ai/blog?id=qwen3.6-27b}},
  year         = {2026}
}

@misc{glm46v,
  title        = {{GLM-4.6V} and {GLM-4.6V-Flash}},
  author       = {{Z.ai}},
  howpublished = {Model release, \url{https://huggingface.co/zai-org/GLM-4.6V-Flash}},
  year         = {2025}
}

@article{gemma2026gemma4,
  title   = {{Gemma} 4 Technical Report},
  author  = {{Gemma Team}},
  journal = {arXiv preprint arXiv:2607.02770},
  year    = {2026}
}

@article{wang2025internvl35,
  title   = {{InternVL3.5}: Advancing Open-Source Multimodal Models in Versatility, Reasoning, and Efficiency},
  author  = {Wang, Weiyun and Gao, Zhangwei and Gu, Lixin and Pu, Hengjun and Cui, Long and Wei, Xingguang and Liu, Zhaoyang and Jing, Linglin and others},
  journal = {arXiv preprint arXiv:2508.18265},
  year    = {2025}
}

@article{zhang2024vinoground,
  title   = {{Vinoground}: Scrutinizing {LMMs} over Dense Temporal Reasoning with Short Videos},
  author  = {Zhang, Jianrui and Cai, Mu and Lee, Yong Jae},
  journal = {arXiv preprint arXiv:2410.02763},
  year    = {2024}
}

@inproceedings{ballout2025splice,
  title     = {Can you {SPLICE} it together? {A} Human Curated Benchmark for Probing Visual Reasoning in {VLMs}},
  author    = {Ballout, Mohamad and Wilfred, Okajevo and Yaghoubi, Seyedalireza and Abdelmoneim, Nohayr Muhammad and Mayer, Julius and Bruni, Elia},
  booktitle = {Findings Conf. Empirical Methods Nat. Lang. Process.},
  year      = {2025}
}

@inproceedings{pei2026tempcloze,
  title     = {{TempCloze}: Can {Video-LLMs} Identify the Missing Middle?},
  author    = {Pei, Wenqi and Zhao, Henry Hengyuan and Liu, Yilai and Meng, Jiahao and Chen, Han and Wang, Ziyu and Du, Hongyang},
  booktitle = {Findings Conf. Empirical Methods Nat. Lang. Process.},
  year      = {2026}
}

@inproceedings{ahn2026what,
  title     = {What Happens When: Learning Temporal Orders of Events in Videos},
  author    = {Ahn, Daechul and Choi, Yura and Choi, Hyeonbeom and Cho, Seongwon and Kim, San and Choi, Jonghyun},
  booktitle = {IEEE Winter Conf. Appl. Comput. Vis.},
  year      = {2026}
}

@article{feng2025breaking,
  title   = {Breaking Down Video {LLM} Benchmarks: Knowledge, Spatial Perception, or True Temporal Understanding?},
  author  = {Feng, Bo and Lai, Zhengfeng and Li, Shiyu and Wang, Zizhen and Wang, Simon and Huang, Ping and Cao, Meng},
  journal = {arXiv preprint arXiv:2505.14321},
  year    = {2025}
}

@article{cai2024temporalbench,
  title   = {{TemporalBench}: Benchmarking Fine-grained Temporal Understanding for Multimodal Video Models},
  author  = {Cai, Mu and Tan, Reuben and Zhang, Jianrui and Zou, Bocheng and Zhang, Kai and Yao, Feng and Zhu, Fangrui and Gu, Jing and Zhong, Yiwu and Shang, Yuzhang and Dou, Yao and Park, Jaden and Gao, Jianfeng and Lee, Yong Jae and Yang, Jianwei},
  journal = {arXiv preprint arXiv:2410.10818},
  year    = {2024}
}
